\documentclass[letterpaper, 10 pt, conference]{ieeeconf}
\IEEEoverridecommandlockouts
\usepackage{amsmath,amssymb,amsfonts}
\usepackage{algorithmic}
\usepackage{graphicx}
\usepackage{textcomp}
\usepackage{comment}
\usepackage{wrapfig}
\usepackage{booktabs}
\usepackage{array}
\usepackage[caption=false,font=footnotesize]{subfig}

\usepackage[table]{xcolor}

\usepackage{cite}

\newcommand{\yes}{\checkmark}
\newcommand{\no}{--}

\newcolumntype{C}[1]{>{\centering\arraybackslash}p{#1}}
\definecolor{ourrow}{gray}{0.92}

\usepackage[normalem]{ulem}

\begin{document}
\title{\LARGE \bf Design of a Uniform Twisted-String Actuator for Robotic Motion\\
}

\author{Nils Roede$^{1}$, Jack Yan$^{1}$, and Mark Yim$^{1}$%
\thanks{This material is based upon work supported by the National Science Foundation Graduate Research Fellowship Program under Grant No. DGE-2236662. Any opinions, findings, and conclusions or recommendations expressed in this material are those of the authors and do not necessarily reflect the views of the National Science Foundation.}%
\thanks{$^{1}$All authors are from the Department of Mechanical Engineering and Applied Mechanics, University of Pennsylvania, Philadelphia, PA 19104 USA, {\tt\small \{roede, yan25, yim\}@engineering.upenn.edu}}%
}

\maketitle
\thispagestyle{empty}
\pagestyle{empty}

\begin{abstract}
Twisted-string actuators (TSAs) offer considerable potential as compact, lightweight, and compliant actuators for robotic systems. Traditional TSAs are limited by nonlinear transmission, narrow usable stroke, and lifecycle constraints which have restricted their broader adoption in robotics. This work introduces the uniform twisted-string actuator (UTSA), in which the introduction of a linkage causes the tensile elements to wrap at a constant angle. The resulting design provides a high stroke without overtwisting/coiling, together with intrinsically constant transmission and improved high-stroke durability.
We demonstrate a highly linear transmission and improved performance over alternative TSAs, with stroke solely constrained by linkage design but experimentally demonstrated to 82\%. We also evaluate the UTSA lifecycle at 63\% stroke, reaching a lifecycle count of 46,828.
The actuators are then integrated into two different motor module designs and a 3-DoF robotic arm with closed-loop position control. These results demonstrate how the UTSA design addresses key limitations of conventional TSAs and enables high-stroke, scalable compact robotic joints.

\end{abstract}

\section{Introduction}

Twisted-string actuators (TSAs) are used to convert a small motor with high speed and low torque into a high-force linear actuator by twisting two or more tensile elements together to create a contracting force. They are attractive for robotics applications due to their mechanical simplicity, low weight, low cost, low noise, compact form, low reflected inertia, and shock absorption from passive compliance \cite{Palli2013ModelingControlTSA,Gaponov2014TSAStudy}. Despite being studied for decades (with twisted string mechanisms in existence for centuries), conventional TSAs are still subject to notable drawbacks, specifically nonlinear transmission, low stroke length, and short lifetime measured in cycles before failure  \cite{Seo2026DualDrum, Usman2017LifeCycle}. These limitations are especially unfavorable for robotic joints due to increased control and mechanical complexity, maintenance overhead, and low range of motion, limiting their adoption in robotic systems \cite{Lee2020Bidirectional}.

Conventional twisted-string actuators have a nonlinear transmission, which increases modeling difficulty and wear on the tensile elements. This nonlinearity is a result of variable contraction distance per motor revolution as twist in the strings accumulates. The nonlinearity also makes it difficult to add multiple TSAs in parallel. Theoretically, combining TSAs could allow for compact scalable actuation, but reliable linear performance would help enable equal load sharing.

W\"{u}rtz et al. presented an early robotic TSA formulation in 2010, along with Godler and Sonoda who used similar actuators in operation of a multi-fingered robot hand \cite{Wurtz2010TwistedStringActuationSystem, Godler2010TSAHand}. Palli et al. presented one of the canonical models of TSA behavior, introducing equations, experimental validation, and a strategy for force control used in compact tendon-based robotic actuation \cite{Palli2013ModelingControlTSA}. Gaponov et al. improved upon the TSA model and characterized several string constructions, showing that the revised model predicted practical actuator data more accurately than the original \cite{Gaponov2014TSAStudy}.

\begin{figure}[t]
    \subfloat{%
        \includegraphics[width=0.5\linewidth]{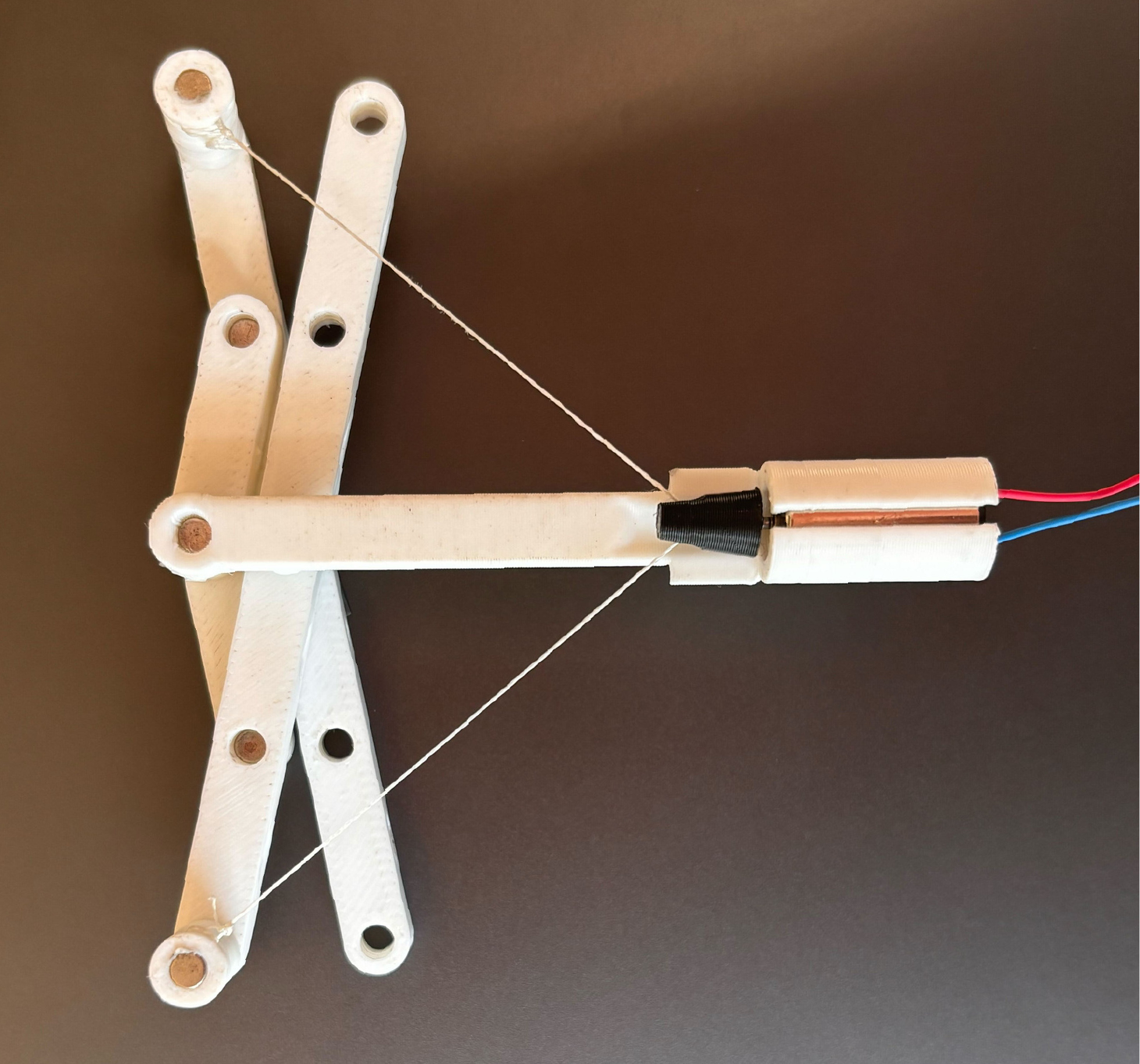}%
    }
    \hfill
    \subfloat{%
        \includegraphics[width=0.5\linewidth]{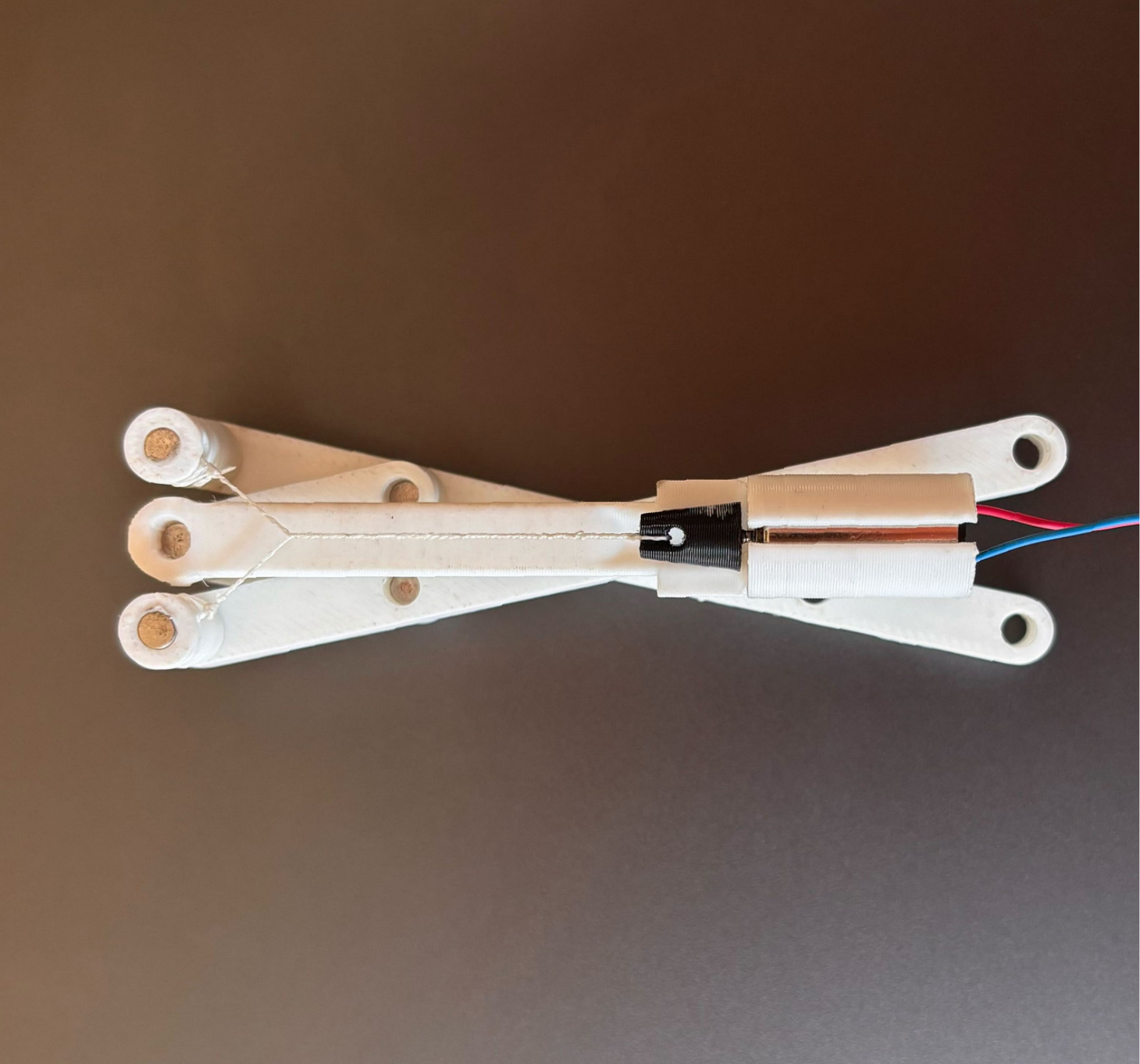}%
    }
    \caption{Photo of the UTSA prototype with string fully wrapped (right) and fully unwrapped (left).}
    \label{fig:tsa-schematic}
\end{figure}

Several later TSA studies extend the design space beyond the basic single-mode actuator. Tavakoli et al. modeled and validated a two-phase twisted-string actuation system extending into the overtwist regime, reporting a contraction of up to 81\% of the string length \cite{Tavakoli2016CompactTwoPhaseTSA}.
Khan et al. mechanically compensated for the nonlinear transmission ratio of TSAs by introducing a variable-radius pulley (VRP) to linearize the actuator transmission and support single-motor bidirectional actuation \cite{Khan2019BidirectionalTSA}. Meanwhile, Baek et al. approached the stroke limitation from a different direction, discussing how conventional TSAs are often restricted to roughly 30\% stroke to avoid overtwisting and proposing a twisting-ratio method that achieved 53.44\% stroke without adding hysteresis from overtwisting \cite{Baek2024EnhancingStrokeTSA}. These studies frame a similar underlying engineering problem as the present work: how to obtain more usable output from a compact TSA while managing nonlinearity, hysteresis, efficiency, and lifetime.

Nonlinearity is especially notable for TSAs. A recent comprehensive review identifies nonlinear transmission ratios as a central TSA challenge and notes applications in robotics including surgery, hands, and exoskeletons \cite{Malvezzi2026TSAReview}. Work by Nedelchev et al. shows that a dynamic model accounting for frictional forces and elastic string deformation significantly improves estimation of actuator motor requirements, allowing for TSA torque prediction toward precise control \cite{Nedelchev2020DynamicModelingTSA}. Suthar and Ryu further show that routing TSAs through conduits introduces unwanted pullback and chatter, leading to pre-twisting before actuator operation \cite{Suthar2023TSAConduit}. More recent data by Zheng et al. emphasizes that TSA displacement under variable load is strongly load-dependent and nonlinear, attributing the behavior to geometric and material changes as the actuator strings twist together \cite{Zheng2025DataDrivenTSAHand}.

This work introduces a novel actuator design called the uniform twisted-string actuator (UTSA). In the UTSA design, a linkage is used, causing the string to wrap at a constant angle throughout the full range of motion.  This addresses the three weaknesses of the conventional TSA without losing the other benefits: 1) linear relationship between motor rotation and linkage motion, 2) increased  usable range of motion, only limited by the linkage, and 3) elimination of axial sliding friction between the strands as they wrap/unwrap, increasing lifetime.

This paper is organized as follows. The general  approach to the UTSA is described in Section~\ref{sec:functional_concept}, followed by the theoretical model in which we show that the string wrap angle theoretically remains constant (Section~\ref{sec:theory}). This is followed by a  description of an integrated module that houses the link structure, electronics and string (Section~\ref{sec:design}) and the performance of that design including validation of linearity and lifecycle over a large stroke in Section~\ref{sec:actuator_capabilities}. The paper finishes with a demonstration of UTSA modules in a small-scale robotic arm (Section~\ref{sec:demo}) followed by conclusions and future work.

\section{Functional Concept}
\label{sec:functional_concept}
In a conventional TSA, a supporting frame constrains the relative positions of the motor and string endpoints. Although typically application-specific and excluded from the transmission definition, it is functionally integral to the actuator. Motor rotation twists the strings, reducing their effective axial length and thereby converting rotational input into linear displacement.

In the proposed UTSA mechanism, the motor is mounted to a dedicated motor link that is attached to a parallelogram four-bar linkage. The two links opposite the motor are extended to twice the nominal link length such that their endpoints and the motor-link endpoint are collinear, as shown in Fig.~\ref{fig:model-utsa}. The two strings are attached between the motor and the respective collinear endpoints of the extended links.

Motor rotation twists the strings, increasing the length of the wrapped portion while decreasing the length of the unwrapped portions, which generates tensile forces that draw the extended-link endpoints toward one another. This configuration redirects the actuation direction perpendicular to the conventional TSA string axis, contracting the actuator orthogonally to the direction of twist propagation. As long as the strings remain in tension, the angle between each string and the motor axis directly determines the corresponding wrap angle.

In order to ensure symmetric uniform winding, a sliding pin joins the motor link to the free joint of the four-bar linkage. This pin constrains the motor link so that it cannot be pulled toward either of the string anchor points, but instead slides linearly in the direction of twist propagation. 

\section{Theoretical Model}
\label{sec:theory}
This section develops a theoretical model for the uniform twisted-string actuator proving the uniformity under given assumptions. The model is intended to predict the relationship between motor input, actuator contraction, linkage displacement, and output force.

\subsection{Model Inputs and Outputs}

For actuator $i$, define the motor torque, motor angle, actuator
contraction, and actuator tensile force as
\begin{align*}
    \tau_i &= \text{motor output torque}, \\
    \theta_i &= \text{accumulated motor shaft angular position}, \\
    x_i &= \text{actuator linkage contraction (between string mounts)}, \\
    F_i &= \text{tensile force generated by actuator } i.
\end{align*}

The goal of the model is to predict the chain
\begin{equation}
    \tau_i,\theta_i
    \rightarrow
    x_i
    \rightarrow
    F_i
\end{equation}

\begin{figure}[t]
    \centering

    \subfloat[]{%
        \includegraphics[width=0.42\linewidth]{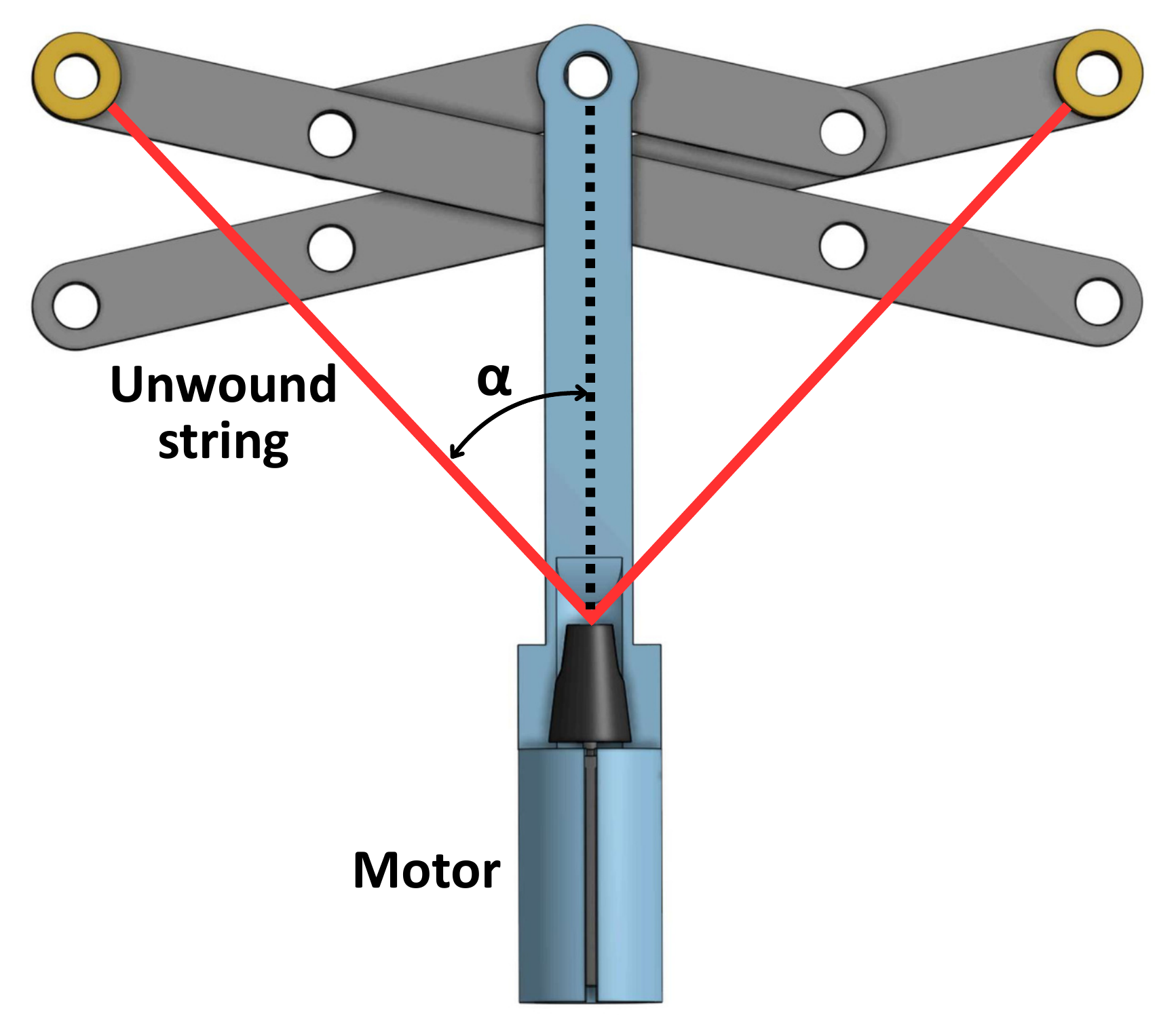}%
        \label{fig:model-utsa-a}%
    }
    \hfill
    \subfloat[]{%
        \includegraphics[width=0.38\linewidth]{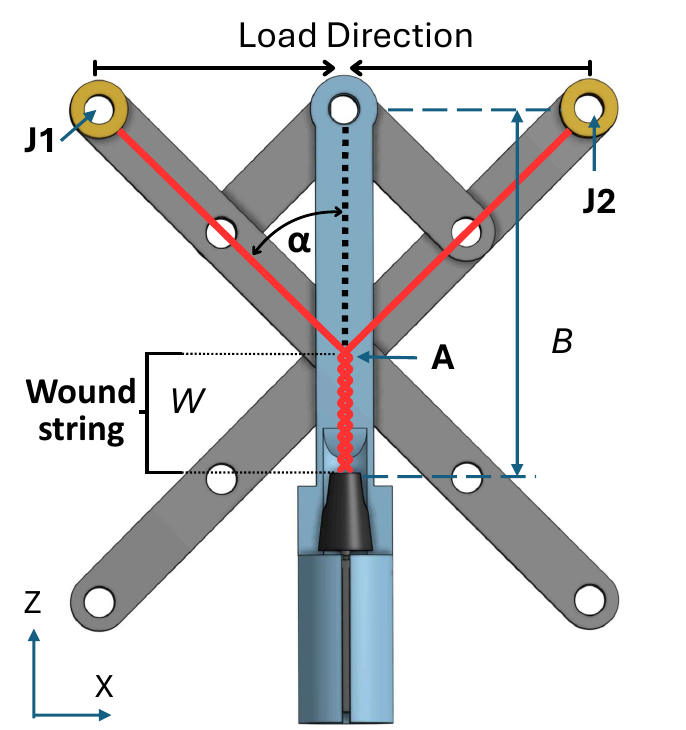}%
        \label{fig:model-utsa-b}%
    }
    \hfill
    \subfloat[]{%
        \includegraphics[width=0.18\linewidth]{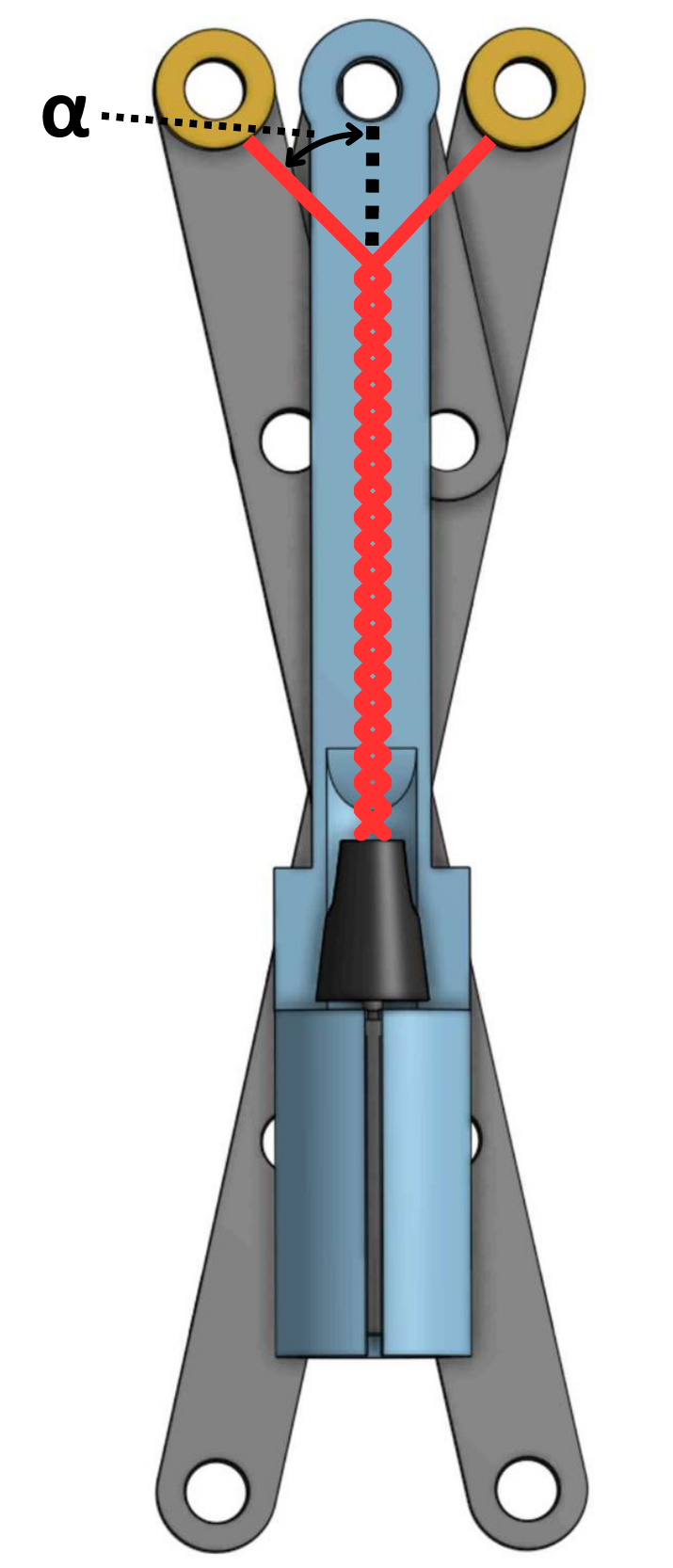}%
        \label{fig:model-utsa-c}%
    }

    \caption{UTSA states. String twist propagates vertically, but actuator contracts horizontally. 
    (a)~Fully relaxed actuator. 
    (b)~Partially contracted actuator. 
    (c)~Fully contracted actuator.}
    \label{fig:model-utsa}
\end{figure}

\subsection{Uniform Twisted-String Actuator Kinematics}
\label{subsec:utsa-kinematics}

For a conventional twisted-string actuator, actuation is nonlinear since the
helix angle changes as the strings twist. A simple geometric model where the actuator acts along the Z-axis instead of the X-axis as in our case, is
\begin{equation}
    z_i(\theta_i)
    =
    L_i
    -
    \sqrt{L_i^2 - r_i^2\theta_i^2},
\end{equation}
where $L_i$ is the initial string length and $r_i$ is the effective twist radius \cite{Wurtz2010TwistedStringActuationSystem}.
The corresponding transmission ratio is
\begin{equation}
    p_i(\theta_i)
    =
    \frac{\partial z_i}{\partial \theta_i}
    =
    \frac{r_i^2\theta_i}{\sqrt{L_i^2-r_i^2\theta_i^2}}.
\end{equation}

\begin{figure}[t]
    \centering
        \centering
        \includegraphics[width=0.4\textwidth]{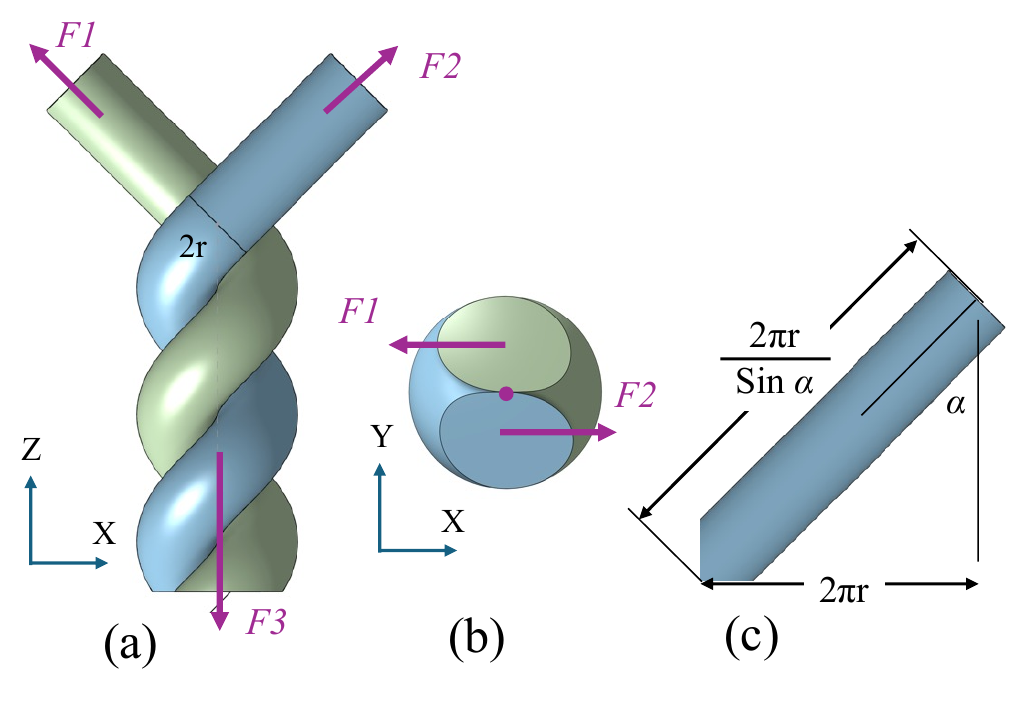}
       \caption{Closeup of the twisted string showing force balance. (a) Side view, (b) Top view. Note F1 and F2 form a couple. (c) Equivalent length of string at angle $\alpha$ shown unwrapped.}
      \label{fig:closeup}
\end{figure}

Assuming tight packing and uniform twisting, the string radius is equal to the wrapping radius. Thus, as shown in Fig.~\ref{fig:closeup} (c), with every full wrap of the string each of the two unwrapped string segments is shortened by 
\begin{equation}
    \Delta L_u =\frac{2\pi r}{\sin{\alpha}}
    \label{eq:deltalu}
\end{equation}
where $r$ denotes the string radius, and $\alpha$ is the angle of each string relative to the combined twist axis, both of which are kept constant. As seen in Fig.~\ref{fig:model-utsa}, the actuator linkage contraction can be modeled as
\begin{equation}
    x_i = 2\left(\Delta L_u \sin{\alpha}\right) \left(\frac{\theta_i}{2\pi}\right) = 2r\theta_i
\end{equation}
where $\frac{\theta_i}{2\pi}$ represents the total number of motor rotations. Linkage motion is thus linear relative to motor turning.
The actuator lead in meters per radian is then
\begin{equation}
    p_i = \frac{\partial x_i}{\partial \theta_i} = 2r
    \label{eq:p_i}
\end{equation}
which is constant, independent of the motor angle.

For the uniform twisted-string actuator used in this work and Eq.~(\ref{eq:p_i}) to apply, the string wrapping angle $\alpha$ needs to remain constant. To show that this is the case, we can examine two parts: the lay of the string as it wraps, and the motion of the linkage that governs the resulting angle.  The assumptions we make in this analysis are that: 1) the string is kept in tension, 2) the string does not stretch, and 3) the string is perfectly round.  The last two are not critical but will make the analysis easier as it is geometrically focused.

If the motor and blue link in Fig.~\ref{fig:model-utsa} are fixed to the world reference frame,  the point where the string is being wound (point A) moves in the Z direction. 

As $L_w$ (wrapped string length) grows from wrapping, point A (Fig.~\ref{fig:model-utsa-b}) moves up. The string is assumed inextensible, so the other end of the string  (at {\bf J1} or {\bf J2}) must move, but it is constrained to move in the X direction by the linkage. Each unwrapped string is shortened by $\Delta L_u$ (see Eq.~(\ref{eq:deltalu})) so the joint must move by $\Delta L_u \sin \alpha$ for the string length to remain the same.
With point A moving by $\Delta L_u \cos \alpha$, the ratio of motions of these two points will maintain a constant angle $\alpha$ through the full stroke.

In addition to the force balance externally and between each string we should also consider the internal forces on the string. While the tension is straightforward, the twist of the individual strings is not.  
If the string ends are held rigidly at the linkage end (J1 and J2) and rigidly together at the motor end, each twist of the pair also results in a twist of each individual string (e.g.~if one string were to disappear, the remaining string would have an internal twist of $N$, where $N$ represents the number of twists).

This twist can lead to stress differentials within the string. Repeated lifetime cycles can lead to internal heating, creep fatigue and possibly micro-kink events that UHMWPE fibers are susceptible to \cite{attwood2015compressive}.

The next question is whether the wrap angle remains constant under different tensions and what value of $\alpha$ might be optimal. 

By examining an idealized geometry wrap as in Fig.~\ref{fig:closeup} we can see how two strings interact and the forces on each. Assuming no friction, there will only be pure tension in each string along with the distributed contact force pushing the strings together. As long as there is some positive tension in the string, all forces balance and maintain the position of each section of string.  Fig.~\ref{fig:closeup}(a) shows a free body diagram of forces. With tension $T$, $\|\mathbf{F1}\| = T$ and $\|\mathbf{F2}\| = T$. $\|\mathbf{F3}\|  = {F1}_Z + {F2}_Z  = 2 T \cos \alpha$ and $F1_X + F2_X = 0$.  Note that since all forces are balanced and linear with $T$, forces will remain balanced at different tensions. In addition, Fig.~\ref{fig:closeup}(b) shows that there is a couple formed by $\mathbf{F1}$ and $\mathbf{F2}$. This couple produces a moment that maintains the twist, balanced by the opposing motor torque.

As each wrap is added to the previously wrapped portion, the  balanced forces on that wrapped portion do not change so there is no resulting motion and the wrapped portion grows in a stable fashion.

In rope terminology, the {\em lay angle} is the angle ($\alpha$ in our case) between an individual strand and the rope axis \cite{costello2012theory}. The range of $\alpha$ depends on the intended usage. As indicated in the analysis above, under ideal conditions the twisted portion of the string should remain stable with no slip as twists are added.  In reality, the radius of the string may shrink slightly and the length may grow slightly under increasing tension. Both of these actions would cause $\alpha$ to become smaller under changing tension. We use $\alpha = 45^\circ$ to maintain a relatively tightly wrapped helix and avoid the irregular wrapping associated with larger wrap angles. In cases where $\alpha>45^\circ$ more rubbing between strings may occur, reducing their lifetime.

\subsection{Actuator Force and Transmission Ratio}

Since the UTSA has a constant wrap angle and a linear relation between motor rotations and linear output motion, we can determine a transmission ratio $k$, the distance traveled per motor revolution which is more difficult to determine for TSAs since that ratio is constantly changing. 
\begin{equation*}
    k = 2 L_i \sin \alpha / N_f
\end{equation*}
where $N_f$ is the number of wraps required to achieve full stroke which can be calculated:
\begin{equation*}
    N_f = \frac{L_i }{2 \pi r / \sin \alpha}
\end{equation*}
which yields
\begin{equation}
    k = 4 \pi r
\end{equation}
For a string diameter of 0.25 mm, $r = 0.125$~mm and $k  = 1.6$ mm/rev.

The force transmission can be derived using virtual work:
\begin{equation}
    \tau_{i}\,d\theta_i = F_i\,dx_i
\end{equation}
where $F_i$ is the tensile force delivered by actuator $i$ in the direction of linkage compression (perpendicular to the motor axis). For the constant-lead UTSA model,
\begin{equation}
    p_i = \frac{\partial x_i}{\partial \theta_i}.
\end{equation}
Therefore, the single-actuator tensile force is
\begin{equation}
    F_{i,\text{ideal}}
    =
    \frac{\tau_{i}}{p_i} = \frac{\tau_{i}}{2r}.
\end{equation}

\section{Motor Module Design and Control}
\label{sec:design}
\begin{figure}[t]
    \centering

    \subfloat[]{%
        \includegraphics[width=0.9\linewidth]{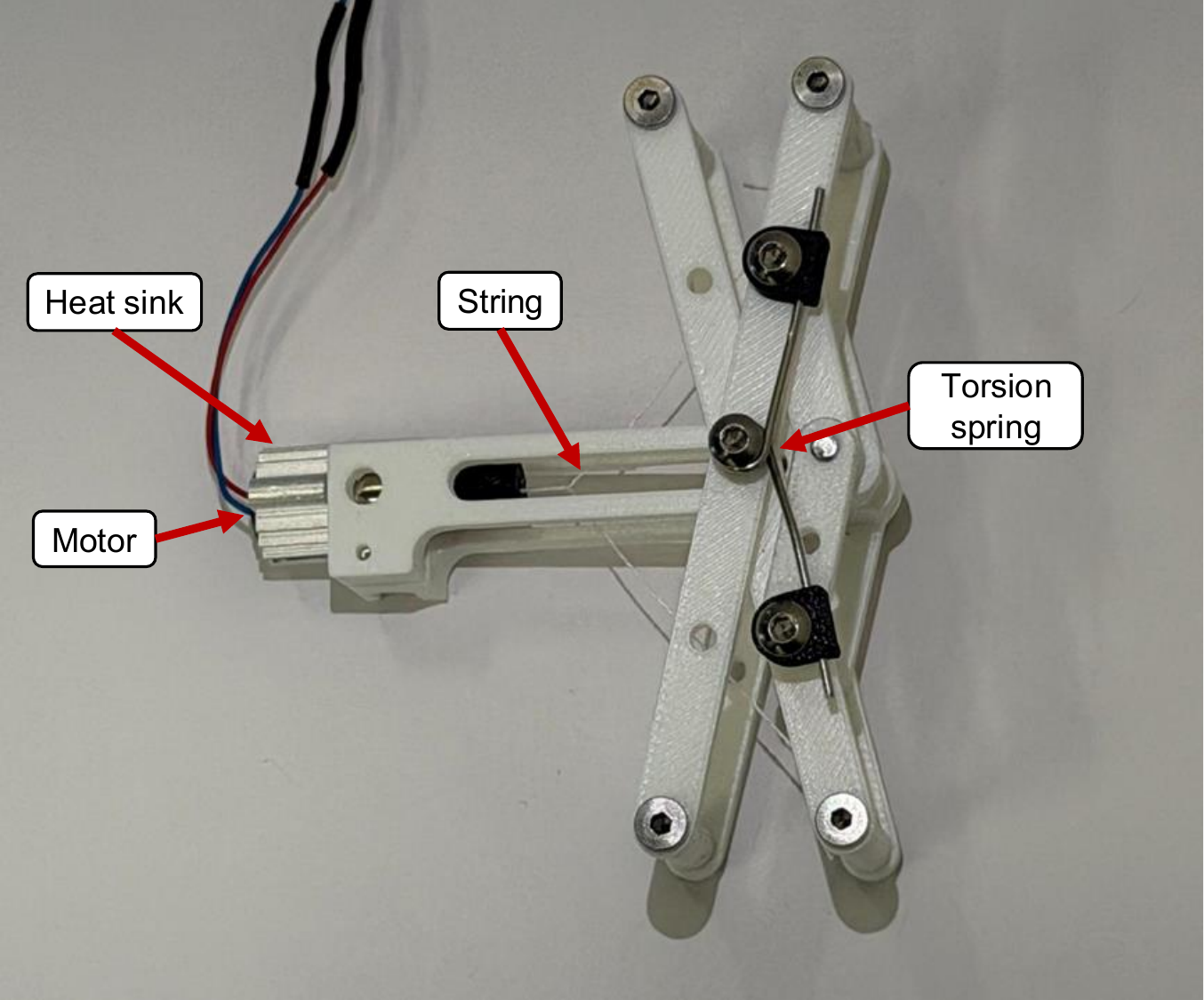}%
        \label{fig:motor-modules-a}%
    }
    \\[2pt]
    \subfloat[]{%
        \includegraphics[width=0.9\linewidth]{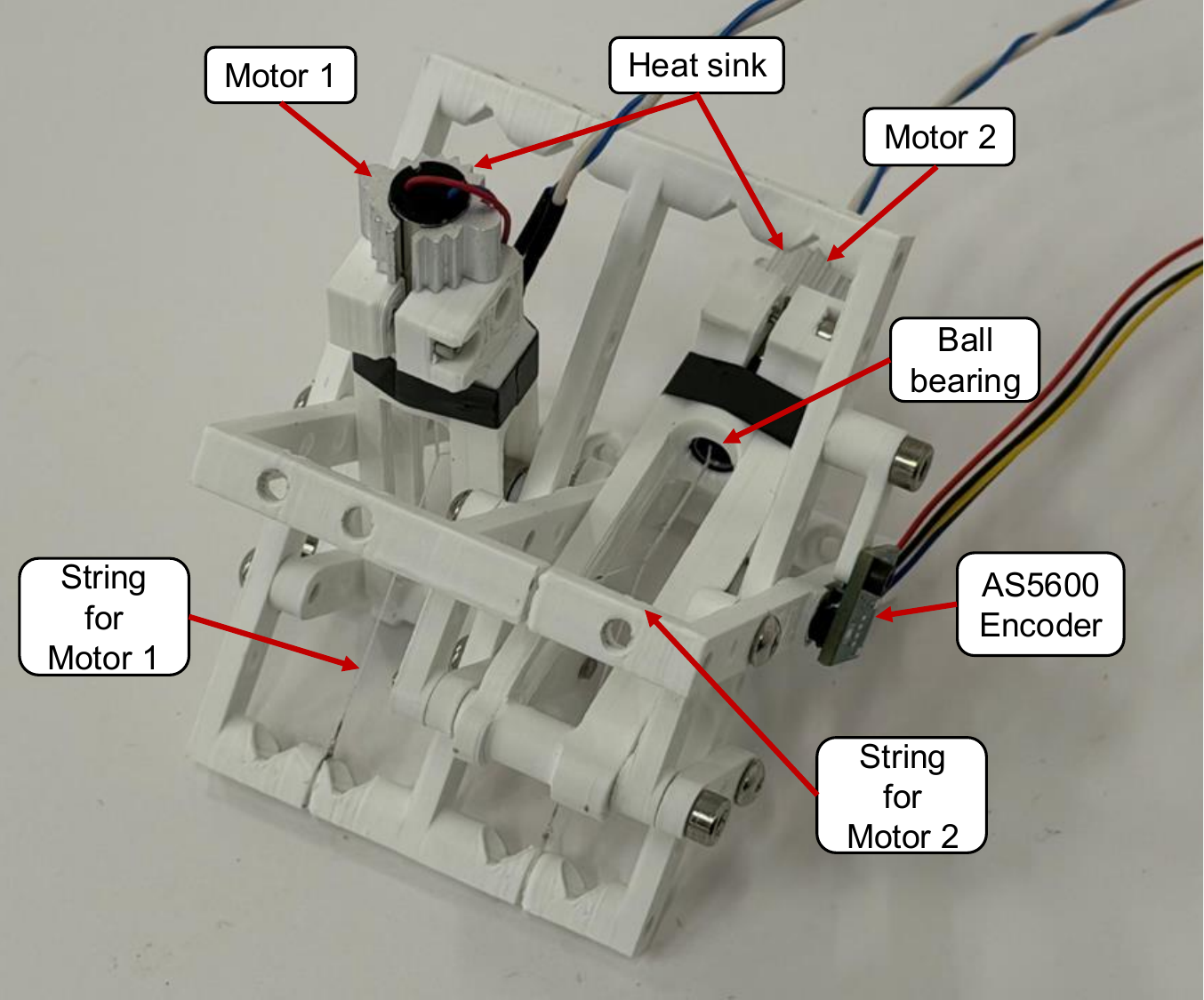}%
        \label{fig:motor-modules-b}%
    }

    \caption{Motor module designs. (a)~Single-motor module with torsional spring. (b)~Antagonistic dual-motor module.}
    \label{fig:motor-modules}
\end{figure}

Since UTSAs generate tensile force only through contraction, their actuation is inherently unidirectional. To achieve bidirectional motion of a motor module, a mechanism is required to provide a restoring opposite force. We present two module designs (Fig.~\ref{fig:motor-modules}) to achieve this capability.

\subsection{Mechanical and Electrical Design}

\paragraph{Single-motor configuration}
The single-motor module pairs a single UTSA with a torsional spring that provides restoring torque to extend the actuator as the UTSA unwinds.

\paragraph{Dual-motor configuration}
The dual-motor module design uses two antagonistic UTSAs oriented perpendicularly. Their strings attach to opposing points on the X-shaped linkage, allowing for each actuator to generate motion in one of the two rotational directions.

The module chassis consists of interlocking 3D-printed PLA (polylactic acid) components. The motor mount is guided along a linear track by a bearing during module motion. A ball bearing surrounding the string fastening point on the motor tip ensures smooth rotational motion. 

Each UTSA is driven by an NFP-D0816-4-6.0 coreless brushed DC motor weighing 4.1~g and operating at 6~V, with a stall torque of 51.7~gf$\cdot$cm and no-load speed of 39,000~rpm \cite{nfp_d0816_datasheet}. The UTSA also uses braided Dyneema string with a nominal diameter of 0.2~mm (actual measured diameter: 0.25~mm). Dyneema is an ultra-high-molecular-weight polyethylene (UHMWPE) fiber, commonly employed in twisted-string actuators and selected for its combination of low density, minimal stretch, and high strength \cite{Gaponov2014TSAStudy,beckman2021fiber}.

A Pololu Qik2s12v10 motor controller drives each motor module. The control board contains two VNH2SP30 brushed DC motor drivers that are each rated for up to 13~A continuous current, providing significant headroom relative to the 2.5--2.8~A peak current drawn by each motor \cite{pololu_qik2s12v10}. Each motor has a circular aluminum heat sink attached to the end to improve heat dissipation. 
An AS5600 magnetic encoder measures the module joint angle, providing position feedback to an ESP32 microcontroller.

\subsection{Control}
\label{sec:control}
Module position is regulated using a proportional-integral (PI) controller, which outputs a pulse width modulation (PWM) duty cycle that is applied to the motors.
For motion in either direction, the corresponding motor is driven by the controller's PWM duty cycle command and the opposing motor is assigned zero duty cycle.  Friction within the inactive actuator's twisted-string transmission provides enough passive resistance to prevent it from free-running as its string unwinds. To hold the module stationary at the desired position, a 1.6\% PWM duty cycle is applied to both motors to apply antagonistic tension.

\section{Actuator Capabilities}
\label{sec:actuator_capabilities}
\begin{table}[t]
    \vspace{1.5mm}
    \centering
    \caption{Comparison of the two UTSA module designs.}
    \label{tab:module_design_comparison}
    \setlength{\tabcolsep}{4pt}
    \renewcommand{\arraystretch}{1.1}
    \begin{tabular}{lcc}
        \hline
        \textbf{Characteristic} & \textbf{Single-motor} & \textbf{Dual-motor} \\
        \hline
        Extended dimensions [mm]       & 81 $\times$ 67 $\times$ 43 & 82 $\times$ 75 $\times$ 66 \\
        Contracted dimensions [mm]     & 24 $\times$ 80 $\times$ 43 & 75 $\times$ 82 $\times$ 66 \\
        Module mass [g]                & 32 & 60 \\
        Full-travel contraction time [s]           & 0.19 & 0.50 \\
        Full-travel extension time [s]           & 0.40 & 0.50 \\
        \hline
    \end{tabular}
\end{table}

\begin{figure}[t]
    \centering
    \includegraphics[width=0.7\linewidth]{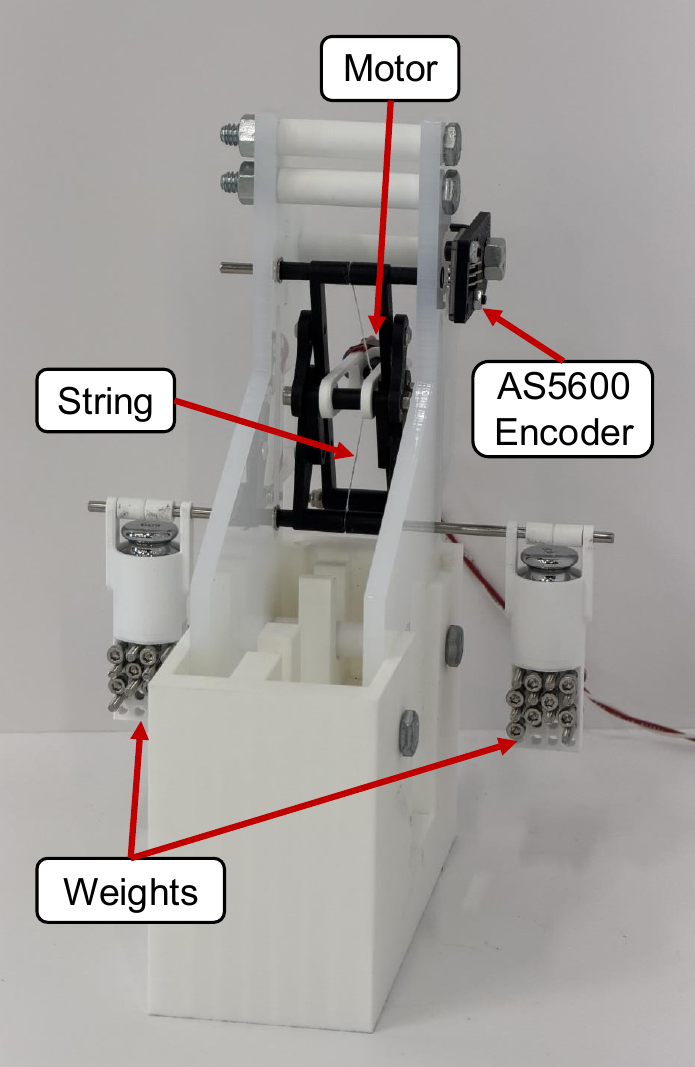}
    \caption{UTSA lifecycle testing device.}
    \label{fig:fatigue-tester}
\end{figure}

The capabilities of both motor module configurations are listed in Table~\ref{tab:module_design_comparison}. The single-motor module design was used for the following actuator capability experiments, but the torsion spring was replaced with weights to provide opposing force to unwind the actuator. All experiments were conducted using the fatigue tester setup in Fig.~\ref{fig:fatigue-tester}. Due to the extra structure added by this tester, the following experiments necessarily used a 63\% stroke rather than the maximum achieved 82\%.

\begin{table*}[t]
  \vspace{1.5mm}
  \centering
  \caption{Comparison of representative twisted-string actuator capabilities
  versus the proposed Uniform Twisted-String Actuator.}
  \label{tab:related_work}
  \footnotesize
  \setlength{\tabcolsep}{5pt}
  \renewcommand{\arraystretch}{1.25}

  \newcommand{\NR}{\text{NR}}

    \newsavebox{\tsatable}
  \sbox{\tsatable}{%
    \begin{tabular}{@{}ll*{4}{C{2cm}}@{}}
      \toprule
      \textbf{Actuator} &
      \textbf{Linear transmission} &
      \textbf{Overtwist/coiling required} &
      \textbf{Maximum contraction} &
      \textbf{Maximum lifecycle} &
      \textbf{Lifecycle load stress [kgf/mm$^2$]}      \\
      \midrule

      \rowcolor{ourrow}
      \textbf{UTSA (ours)}
        & \yes
        & \no
        & 82\%
        & 46,828\textsuperscript{a}
        & 1.59\\

      Conventional TSA~\cite{Palli2013ModelingControlTSA}
        & \no
        & \no
        & 14\%
        & \NR 
        & \NR\\

      Two-phase TSA~\cite{Tavakoli2016CompactTwoPhaseTSA}
        & \no
        & \yes
        & 81\%
        & 1,512\textsuperscript{b}
        & 10.39\\

      String lifetime study~\cite{kang2023string}
        & \no
        & \no
        & 30\%\textsuperscript{c}
        & 129,271\textsuperscript{c} 
        & 1.43\\

      VRP-TSA~\cite{Khan2019BidirectionalTSA}
        & \yes\textsuperscript{d}
        & \no
        & \NR
        & \NR 
        & \NR\\

      Lubricated TSA + VRP~\cite{Lee2020Bidirectional}
        & \yes\textsuperscript{d}
        & \no
        & \NR
        & 4,749
        & \NR\\

      Compliant self-sensing TSA~\cite{Bombara2022CompliantSelfSensingTSA}
        & \no
        & \no\textsuperscript{e}
        & 33.51\%\textsuperscript{f}
        & \NR 
        & \NR\\

      Overtwisted/coiled TSA~\cite{konda2023overtwisting}
        & \no
        & \yes
        & $\sim$70\%\textsuperscript{g}
        & 1,030
        & 1.09\\

      Adjusted twisting-ratio TSA~\cite{Baek2024EnhancingStrokeTSA}
        & \no
        & \no
        & 53.44\%
        & \NR 
        & \NR\\

      DVRD-TSA~\cite{Seo2026DualDrum}
        & \yes\textsuperscript{d}
        & \no
        & 72.5\%
        & \NR
        & \NR\\

      \bottomrule
    \end{tabular}%
  }

  \usebox{\tsatable}

  \vspace{2pt}
  \begin{minipage}{\wd\tsatable}
    \raggedright\footnotesize
     NR~= not reported in a directly comparable form.\\[2pt]
    \textsuperscript{a}\,
    UTSA maximum lifecycle recorded at 63\% stroke.\\[2pt]
    \textsuperscript{b}\,
    Tavakoli et al.\ report 13--1,512 cycles over tested loads of
    2--5~kgf and contraction conditions; lifecycle depends strongly on both. The maximum reported result was 1,512 cycles under a 2~kg load at 19\% stroke.\\[2pt]
    \textsuperscript{c}\,
    Kang et al.\ evaluated at 10--30\% stroke. The maximum reported result was 129,271 cycles for a 2.0~mm Liros Dyneema string under a 9~kg load at 20\% stroke.\\[2pt]
    \textsuperscript{d}\,
    Approximately constant effective transmission ratio is obtained using an
    additional variable-radius pulley or drum mechanism.\\[2pt]
    \textsuperscript{e}\,
    TSA operation does not rely on overtwisting, but constituent SCP strings are themselves pre-coiled.\\[2pt]
    \textsuperscript{f}\,
    Maximum average strain for the 4-ply active SCP-string configuration;
    the 3-ply configuration achieved 29.10\%.\\[2pt]
    \textsuperscript{g}\,
    Approximately 70\% strain for the stiff UHMWPE TSA; the compliant
    SCP-string implementation achieved approximately 60\%.\\[2pt]

  \end{minipage}
\end{table*}

\subsection{Actuator Force Output}
The maximum static pulling force exerted by the actuator was measured using a cantilever beam load cell with an HX711 analog-to-digital converter (ADC). The peak measured static pulling force using this setup was 11.33~N.

\subsection{Actuator Linearity}

\begin{figure}[t]
    \centering
    \subfloat[]{%
        \includegraphics[width=0.98\linewidth]{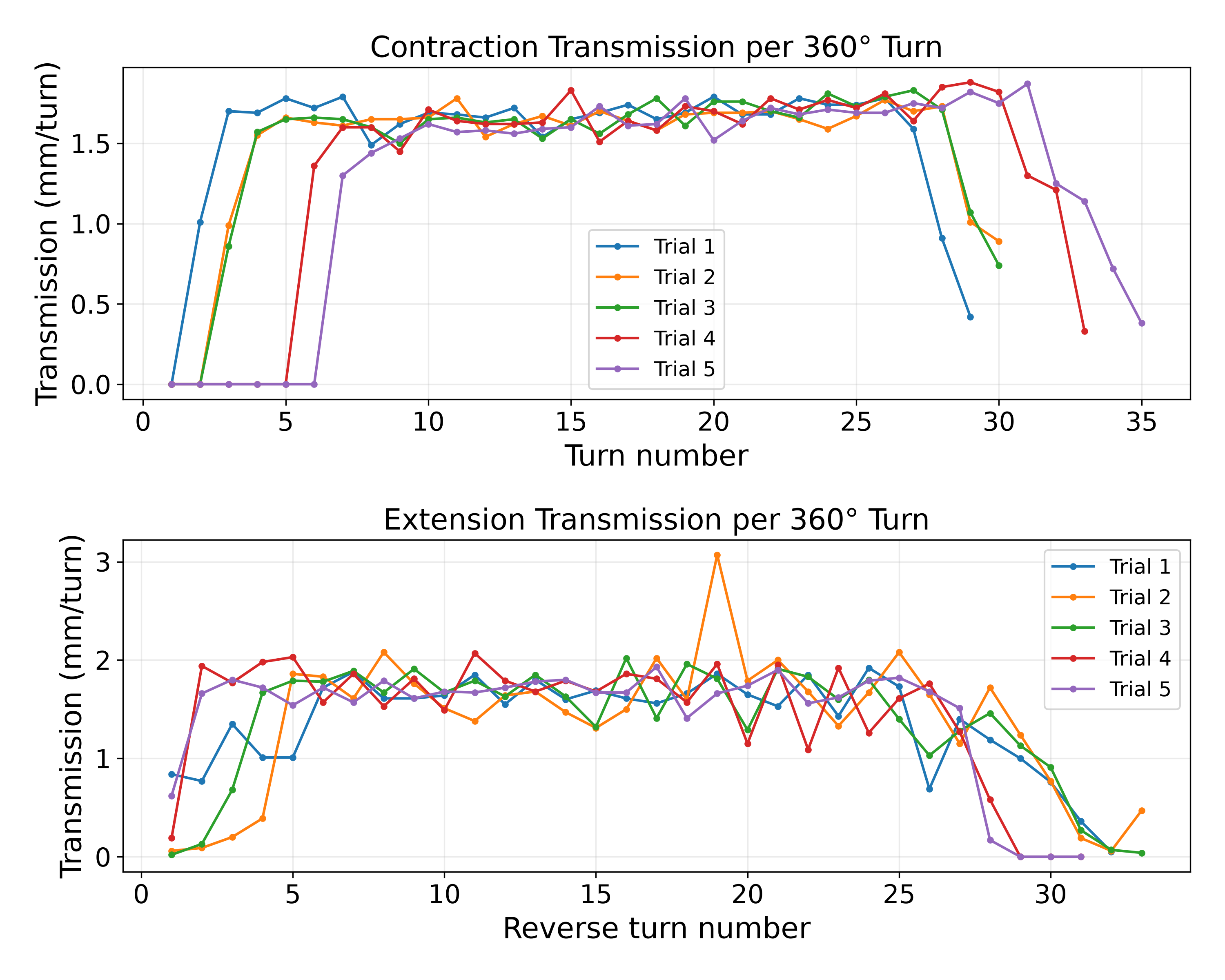}%
        \label{fig:linearity-data-a}%
    }
    \\[2pt]
    \subfloat[]{%
        \includegraphics[width=0.95\linewidth]{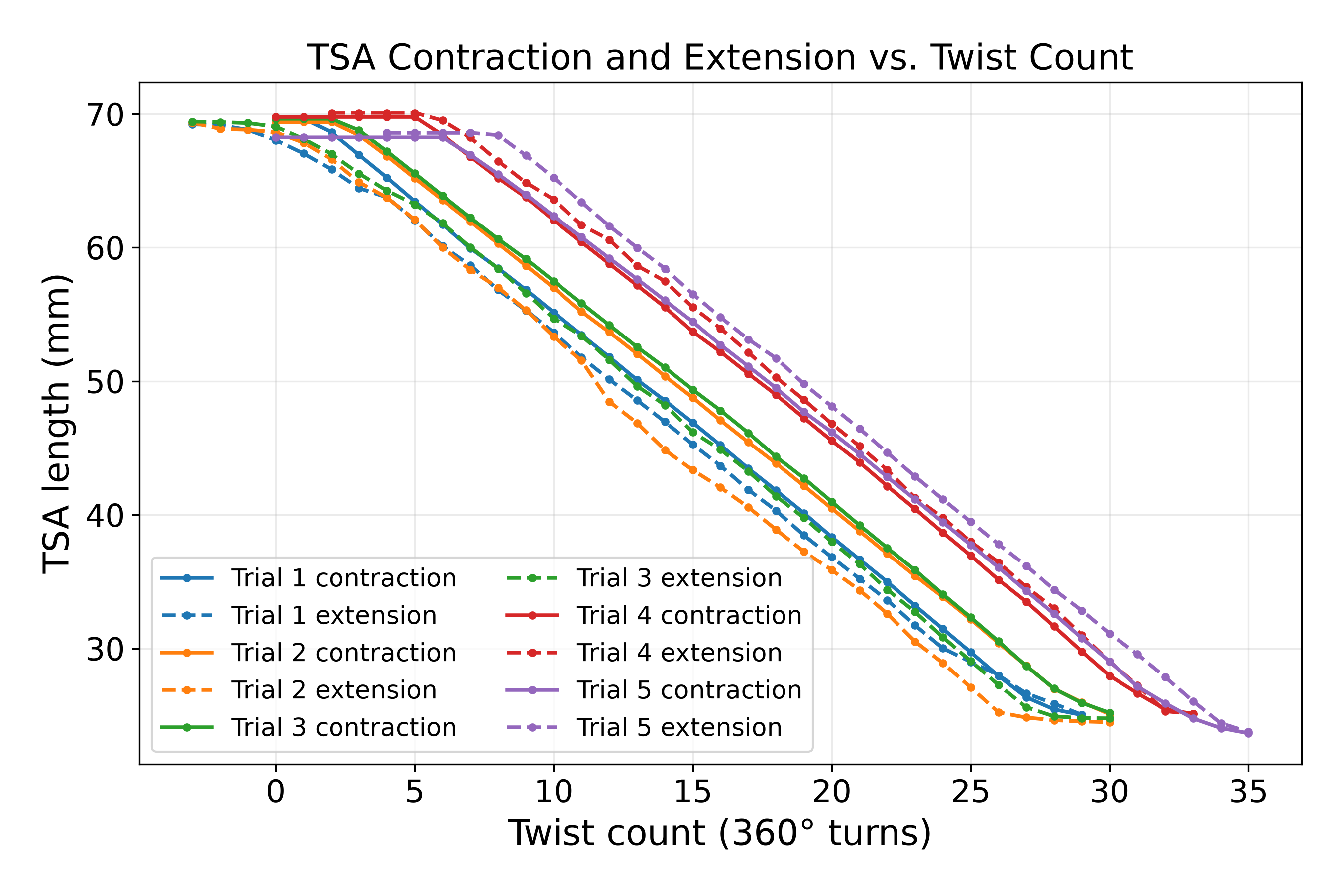}%
        \label{fig:linearity-data-b}%
    }
    \caption{UTSA linear transmission data.}
    \label{fig:linearity-data}
\end{figure}

As derived in Section~\ref{subsec:utsa-kinematics}, the UTSA's transmission is theoretically linear. To experimentally validate this, we manually twisted the motor output shaft and measured actuator contraction at each full rotation. A total applied load of 108~g was attached to the actuator to maintain tension in the actuator and provide an opposing force to enable actuator extension.

The active-region transmission was measured at $1.62 \pm 0.20$~mm/turn during contraction, and $1.66 \pm 0.27$~mm/turn during extension. This active region was determined by thresholding values at 50\% of the median positive step and selecting the longest active run. This bypasses the plateaus at either end of each trial to determine statistics for only the fully engaged, approximately linear portion of the stroke.

As can be seen in Fig.~\ref{fig:linearity-data}, in each trial, the translational motion is highly linear with each motor rotation. The main differences occur at each end. As the UTSA starts to twist the string, there is a region of minimal contraction before the string is fully tensioned. This is dependent on hysteresis and string elongation, as over time, more turns will be required in the beginning to reach the initial point of full tension.  As the string reaches its fully wound state, there are diminishing returns with the final few motor rotations. In practice, the two extremes can be avoided to circumvent these nonlinear regions.

It is interesting to note that the extension transmission ratio has substantially greater noise variability than the contraction transmission. This is due to variable friction between the strands as the actuator unwinds, resulting in small jumps and snags during extension. Additionally, when measuring contraction the necessary amount of force is manually applied to complete a full motor turn, whereas to measure extension the actuator is back-driven only by the attached weights, increasing variability in string tension.

Unlike variable-radius pulley approaches, which compensate for the nonlinear TSA transmission using an additional parameter-specific transmission stage, the UTSA generates an approximately constant transmission ratio through the actuator geometry itself while still permitting large physical contraction. This avoids the need to create and integrate a shaped pulley matched to the string geometry and operating range, and could allow for simpler load sharing and parallelization when integrating multiple actuators together.

\subsection{Stroke Percentage and Extension/Contraction Ratio}

The range of motion of TSAs is a function of the string length.  The stroke achievable by a traditional TSA is usually under 30\% of the total string length.  Most actuators operate nominally at approximately 10 to 20\% stroke. While larger values are possible, overtwisting and snarling occur, severely reducing lifetime and producing irregular motion. 

In linear actuators, the contracted-to-extended length ratio ($\lambda = L/L_0$) is often of more interest, where $L_0$ represents the fully extended actuator length.  Since the string length often dominates the overall length of the actuator, the stroke percentage can act as a proxy adding some overhead for the motors and structure that are not part of the string.  For traditional TSAs that operate at 20\% stroke percentage, $\lambda = 0.8$.  Smaller $\lambda$ indicates a larger stroke. 

In our case, our linear axis motion of interest is perpendicular to the wrapped string axis. The string ends attach to two bars that each rotate nearly 90 degrees, with the maximum rotation ultimately limited by collisions between structural elements and therefore by link and joint thickness (Fig.~\ref{fig:model-utsa}). With the string fully extended, the two ends are 75.04~mm apart and 13.23~mm apart when the string is fully wrapped yielding a stroke length of 61.81~mm and maximum contraction of 82\%. This yields $\lambda= 13.23/75.04 = 0.18$, substantially lower than the typical $\lambda \approx 0.7$--$0.8$.

The extension-to-compression ratio in the direction perpendicular to the wrapped string axis is mostly limited by the motor diameter, link thicknesses, and link lengths. In our case we reach a ratio of about 5.7:1.

\subsection{Fatigue Testing}
To evaluate the durability of the UTSA, we constructed the actuator cycle-life testing apparatus shown in Fig.~\ref{fig:fatigue-tester}. The lifted mass consisted of 3D-printed PLA components, calibration weights, and M3$\times$25 bolts, allowing for granular adjustment of the applied load. The UTSA was driven by an H-bridge motor driver connected to an ESP32. Cyclic fatigue testing of the Dyneema transmission was performed by repeatedly actuating the UTSA until string failure.

\begin{figure}[t]
    \centering
    \includegraphics[width=0.95\linewidth]{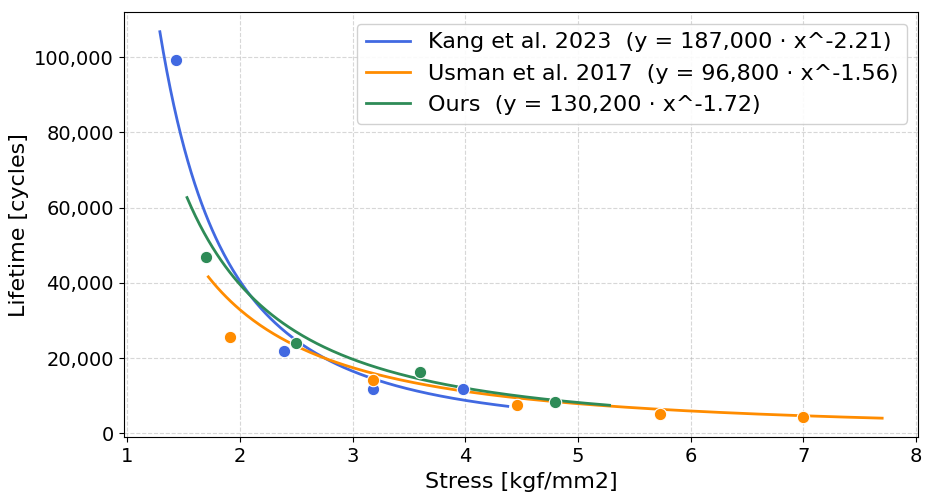}
    \caption{Comparison of published lifecycle data for different loads normalized by string cross-sectional area. Results for our UTSA design were measured at 63\% stroke, while results for Kang et al. and Usman et al. were measured at 20\% stroke.}
    \label{fig:comparingLifetime}
\end{figure}

Fig.~\ref{fig:comparingLifetime} plots the UTSA lifecycle count under varying applied loads. String failure occurred most commonly at the mating point between the two twisted strings when the lifted mass was near the lowest point.

When comparing our lifetime tests to existing state of the art, parameters tested include  diameter of string, number of strings bundled, type of material, load and stroke percentage tested. 
Figure~\ref{fig:comparingLifetime} shows how UTSA compares to the highest performing strings from two papers that studied TSA lifecycle on different string parameters \cite{kang2023string}, \cite{Usman2017LifeCycle}. For a more direct comparison, we can compare those that use UHMWPE materials and normalize the load to have uniform stress (dividing by the nominal cross-sectional area of the strings as calculated from advertised diameters). Coating of UHMWPE materials can make a significant difference in lifetime \cite{Usman2017LifeCycle}, so we are also not including materials that we expect are specially coated for strength. This includes the Liros D-Pro and Gottifredi Evofly78 and SK78, as our Dyneema string was not coated for strength.  The closeness of the general power-law lines for three separate papers is an indication that the stress normalization is reasonable.

Whereas the TSAs in the two prior papers were tested at no more than 30\% stroke (we show their 20\% results), we evaluate the UTSA at 63\% stroke.  Even at this larger stroke, for most cases our system achieves more cycles than those presented in the two lifecycle studies \cite{kang2023string,Usman2017LifeCycle}.

Note that stroke has a very large impact on lifecycles for traditional TSAs. The lifecycle values measured from 10\%, 20\% and 30\% stroke typically decrease by approximately 3- to 5-fold for each additional 10 percentage points of stroke.

\section{Demonstration}
\label{sec:demo}

\begin{figure}[t]
    \centering
        \centering
        \includegraphics[width=0.48\textwidth]{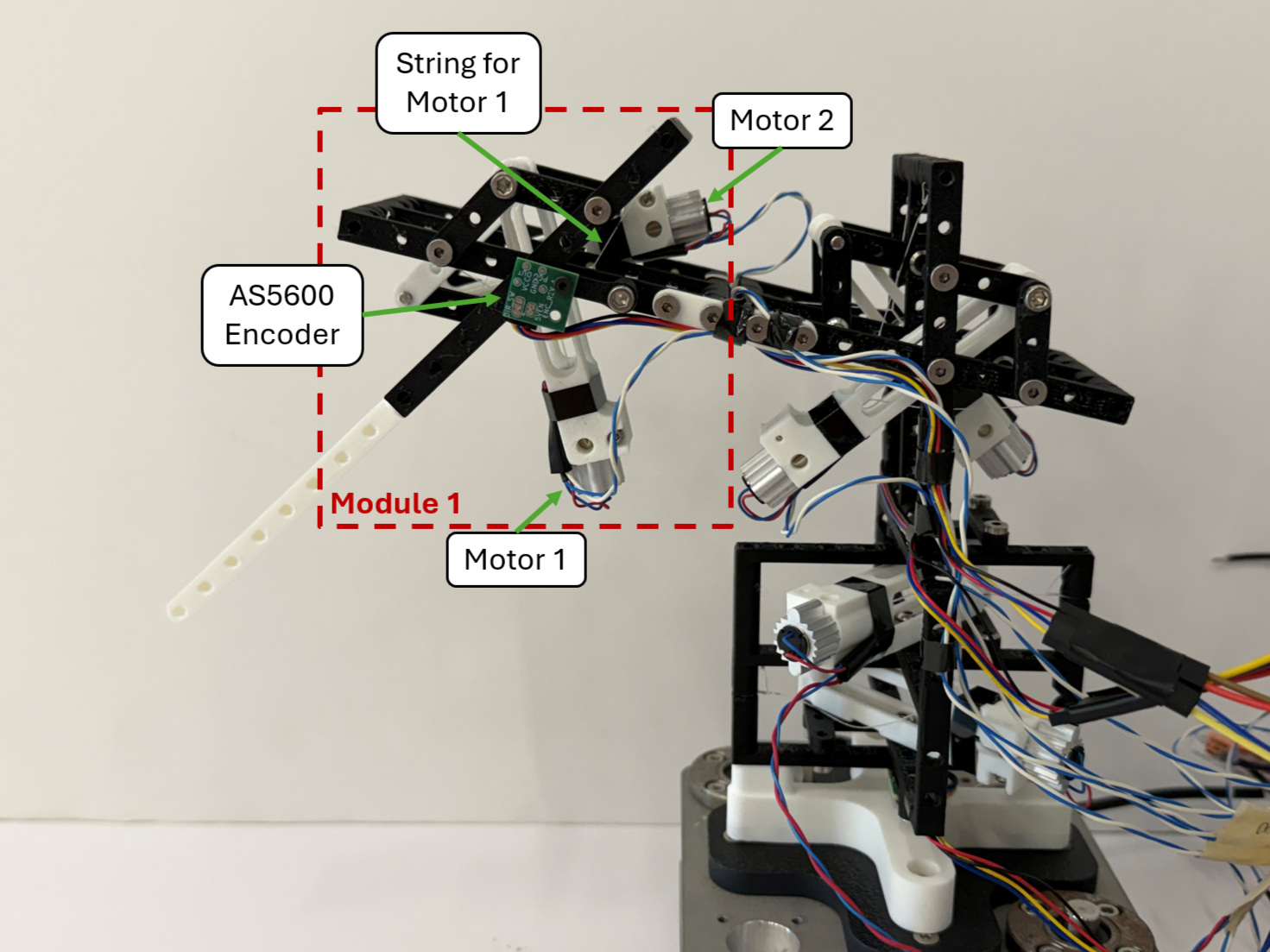}
       \caption{3-module arm with annotations of key components on Module 1.}
      \label{fig:arm-design}
\end{figure}

As an example robotic application, we construct a small robotic arm with three dual-motor modules as shown in  
Fig.~\ref{fig:arm-design}.

The arm has a module at the base to control the rotation of the arm about an axis perpendicular to the table. Two more modules are attached with parallel rotation axes that are perpendicular to the base axis, forming a wrist and elbow joint.

In this configuration, the UTSA linkages directly serve as rotational joints rather than linear actuators. Each module has a maximum range of motion of 120$^\circ$. Note that the transmission function from rotation to rotation in this case is no longer linear. The actuator has a larger mechanical advantage at the end of the stroke as the string wraps. One can estimate the approximate gear ratio between the motor and rotation of the links. The motor rotates approximately 27 revolutions over the module's $120^\circ$ range of motion, which corresponds to an effective 81:1 gear reduction.

Positional tests were performed with this structure using manually commanded inputs for each degree of freedom. The modules use closed-loop position control as described in Section~\ref{sec:control}. The arm is capable of a full, smooth range of motion with a payload of up to 70~g attached to the end effector.

\section{Conclusion and Future Work}

This paper presents the uniform twisted-string actuator (UTSA), a novel tendon-driven actuator for robotic applications. This actuator improves upon prior TSA designs by simultaneously addressing all three of the key limitations of nonlinear transmission, limited stroke, and low lifecycle count at high strokes while maintaining the simplicity, low cost, high force amplification, and low mass. This enables predictable joint control, reliable actuator operation, and integration into durable robotic joints.

\subsection{Future Work}
A larger string diameter or alternate types of Dyneema could likely improve the lifecycle of the UTSAs, but would reduce force/torque amplification. Thus, stronger motors may be necessary to account for thicker strings while further improving UTSA output torque.
The motor module designs could be further improved by strengthening their structural members, reducing friction, and increasing range of motion. These modifications could allow for smoother and more reliable module motion. 
To increase the number of cycles in lifetime testing, we plan to explore minimizing single string twist to reduce creep fatigue, micro-kink formation, and heating due to internal viscous friction, as evidence of these factors appeared upon examination of failed strings.
Additional studies will investigate the parallelization of UTSAs, in which multiple UTSA modules could be combined to additively increase force output and approximate a larger, more powerful actuator.

\section*{Acknowledgment}

The authors wish to thank Heng Yang, Grant Flores-DeWilde, and Matt Rabin
for their help in assembling the test fixture and running extensive tests. The authors also thank Prof. Jee-hwan Ryu 
for pointing out potential string twist issues.
The authors used ChatGPT (OpenAI) as a language assistance tool, including wording improvements, grammar corrections, and formatting refinements.
All technical content was developed and verified by the authors.

\bibliographystyle{IEEEtran}
\bibliography{BibTex/references}

\end{document}